\RequirePackage{fix-cm}
\documentclass[a4paper,10pt]{article}
\usepackage{iftex}
\RequireXeTeX
\usepackage[top=2.75cm,bottom=2.5cm,left=2.5cm,right=2.5cm]{geometry}
\usepackage{placeins,parskip,fancyhdr,graphicx,booktabs,amsmath,tabularx,longtable}
\usepackage{fontspec}
\usepackage{titlesec,xcolor}
\usepackage[most]{tcolorbox}
\usepackage{hyperref}
\definecolor{accent}{HTML}{F08A5D}
\hypersetup{colorlinks=true,linkcolor=accent,citecolor=accent}

\fancypagestyle{cover}{\fancyhf{}\fancyhead[L]{\vskip 4mm\includegraphics[width=35mm,height=6mm]{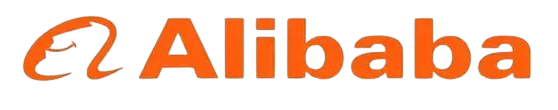}}\fancyfoot[C]{\thepage}}
\hypersetup{urlcolor=black,pdfauthor={Weiyi Lin, Kewei Sun, Zenan Meng, Qingteng Chen, Ding Pan, Jiaxin Li, Ruodan Chen, Yun Wu, Jian Guan, Jianhong Tu, Chengfu Huo, Hu Wei},pdfsubject={Agent-Driven Lab},bookmarksnumbered=true,unicode=true}
\newcommand{\addheading}[1]{\phantomsection\addcontentsline{toc}{section}{#1}\section*{#1}}
\newcommand{\entry}[2]{\par\noindent\hangindent=1.85em\hangafter=1\hypertarget{ref.#1}{}\makebox[1.85em][l]{#1.}#2\par}

\newcommand{\tabhead}[1]{{\sffamily\bfseries #1}}
\newcommand{\tbcap}[1]{\par\noindent #1\par\vspace{4pt}}

\hypersetup{pdftitle={Verifiable autonomous experimentation across virtual and physical laboratories},pdflang={en}}
\titleformat{\section}{\sffamily\bfseries\fontsize{12.5}{16}\selectfont\color{accent}\raggedright\hyphenpenalty=10000}{\thesection}{0.7em}{}
\titleformat{\subsection}{\sffamily\bfseries\fontsize{11}{14}\selectfont\color{accent}\raggedright\hyphenpenalty=10000}{\thesubsection}{0.7em}{}
\titlespacing*{\section}{0pt}{12pt}{5pt}
\titlespacing*{\subsection}{0pt}{7pt}{3pt}
\begin{document}
\pdfbookmark[0]{Verifiable autonomous experimentation across virtual and physical laboratories}{title}
\thispagestyle{cover}
\begingroup
\setlength{\parskip}{0pt}
\centering
{\color{accent}\hrule height 0.5pt}
\vspace{5mm}
{\sffamily\bfseries\fontsize{17}{21}\selectfont Verifiable autonomous experimentation\\across virtual and physical laboratories\par}
\vspace{3mm}
{\sffamily\fontsize{9.4}{11.8}\selectfont Agent-Driven Lab (ADL) Team\enspace\textcolor{accent}{\textbullet}\enspace Technical Report\par}
\vspace{9mm}
\begin{tcolorbox}[enhanced,colback=white,colframe=accent,boxrule=0.5pt,
  left=8mm,right=8mm,top=6mm,bottom=6mm,arc=2.5mm,before skip=0pt,
  grow to left by=1.5pt,grow to right by=1.5pt]
{\sffamily\bfseries\fontsize{12}{12}\selectfont\color{accent}Abstract\par}
\vspace{2mm}
\fontsize{9.7}{12.25}\selectfont\setlength{\parskip}{3pt}
AI for science is expanding from data analysis to autonomous wet-lab experimentation. We developed Agent-Driven Lab (ADL), a platform whose Unified Laboratory Protocol (ULP) provides a uniform interface for simulated and physical instruments. Through this interface, agents can repeatedly test and refine experimental protocols in simulation and then validate them on physical instruments without changing code or prompts.
\par
Using ADL, we evaluated six frontier models for scientific and embodied autonomy on 60 tasks spanning biology, chemistry, materials science and physics. The models generally orchestrated predefined workflows well, but performed markedly worse in iterative exploration guided by experimental feedback, and none scored above zero on any of the five long-horizon cross-device tasks. To test whether experimental feedback can directly improve instrument operation, we trained the open-source model Qwen3.8-27B on 64 single-instrument tasks from a separate task bank, using independent scores derived from raw simulated readings and action logs as reinforcement learning rewards. On 16 held-out simulation tasks, the model's mean score rose by 35.9\%—improving on 7 of the 11 tasks involving instrument categories absent from training—suggesting that simulation feedback helps transfer instrument skills to new tasks.
\par
To test whether protocols developed in simulation can be executed on physical instruments, we used Qwen4-Max in two wet-lab tasks of increasing difficulty. In the prescribed nanopore sequencing library-loading workflow, Qwen4-Max completed library loading and sequencing software operation in both simulation and the laboratory. In a single-sample bicinchoninic acid (BCA) protein assay, the agent independently designed the protocol, controlled the instruments and analyzed the readings, with human assistance limited to plate transfers and on-site checks.
\par
In the BCA assay, Qwen4-Max earned full marks in the initial simulation but failed its first laboratory run because of anomalous blank-well readings. Combining laboratory measurements and annotations from biology experts, we incorporated previously omitted effects such as droplet retention on pipette tips into the simulator, reproducing this anomaly. During rehearsals within a fixed round budget in the calibrated simulator, the model independently revised its pipetting plan from action logs and readings; after passing rehearsal quality control, this protocol was deployed to a second physical run and measured the sample's protein concentration. Reviewing the execution records further, experts noted that the model did not start preheating the plate reader until after plate transfer, whereas the simulator substantially underestimated warm-up time. After recalibrating the simulator with physical temperature logs, the model preheated the plate reader earlier so that instrument warm-up proceeded alongside sample preparation.
\par
ADL offers a practical path toward autonomous experimentation by combining agent evaluation, training in simulation and validation in the wet laboratory. Researchers can use simulation feedback to train models and physical experiment records to continually calibrate simulators, helping AI for science move from analyzing existing data to designing experiments autonomously and gathering new evidence to test scientific hypotheses.\par
\end{tcolorbox}
\endgroup
\clearpage

\fontsize{10}{12.8}\selectfont
\fontsize{9.9}{11.9}\selectfont\setlength{\parskip}{3pt}
\FloatBarrier
\section{Introduction}
When a measurement departs from expectations, researchers must decide whether to repeat it, adjust instrument settings or revise the protocol. A central challenge for autonomous experimentation is whether scientific agents can make such decisions using evidence they collect themselves. Laboratory automation has linked execution, measurement and protocol refinement in a closed loop \hyperlink{ref.1}{[1–4]}. Agents based on large language models have also participated in experimental planning, instrument control and result analysis, and can collaborate through multi-agent workflows to propose protocols for validation \hyperlink{ref.4}{[4–7]}. Yet existing benchmarks focus largely on scientific knowledge, literature interpretation or the analysis of existing data, revealing less about how agents generate new evidence through active experimentation and decide what to do next \hyperlink{ref.8}{[8–10]}.\par
To systematically evaluate and improve how agents adapt protocols from experimental evidence, simulation offers a repeatable testing environment—but will a protocol that performs well in simulation yield reliable results on physical instruments? SiLA 2 and PyLabRobot have advanced the standardization of instrument interfaces \hyperlink{ref.11}{[11, 12]}, and digital twins and laboratory simulators support protocol rehearsal before physical execution \hyperlink{ref.13}{[13, 14]}. Even with identical commands sent through the same interface, however, simulated and physical instruments can respond differently. Existing simulators typically emphasize idealized physicochemical processes and capture execution deviations only partially; for example, a simulator may assume complete liquid transfer, whereas droplets retained on a pipette tip during small-volume pipetting can reduce the volume actually delivered \hyperlink{ref.15}{[15]}. Comparing an agent's commands with executed instrument actions and resulting measurements within a unified record is necessary to identify omitted factors and calibrate the simulator for iterative protocol refinement.\par
To this end, we developed the Agent-Driven Lab (ADL) platform and the Unified Laboratory Protocol (ULP) (Fig. 1). ULP provides a common instrument interface across simulated and physical instruments, allowing agents to switch between virtual and physical environments without changing code or prompts. ADL records agent commands, executed device actions, raw instrument readings and human handoffs in chronological order, supporting independent offline scoring and reinforcement learning rewards as well as discrepancy tracing and simulator calibration. Before a laboratory run, agents can rehearse an entire protocol in the calibrated simulator; during physical execution, the platform checks equipment state and safety constraints before issuing each write command.\par
\begin{figure}[!htbp]
\centering
\includegraphics[width=\linewidth]{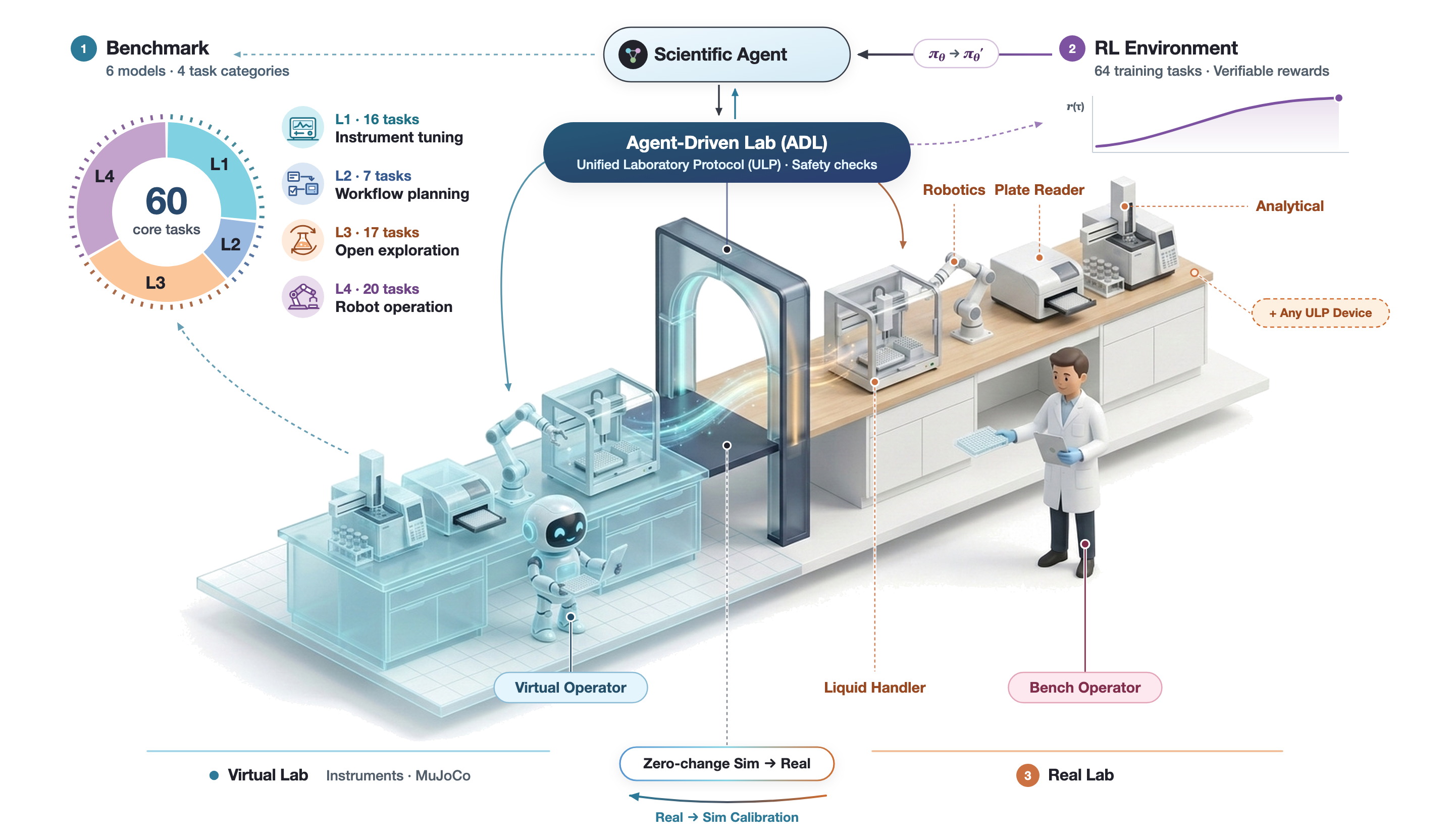}\par
\vspace{5pt}
\begin{minipage}{\linewidth}
\fontsize{8.9}{10.9}\selectfont
\setlength{\parskip}{0pt}
{\sffamily\bfseries Fig. 1 {\rmfamily\mdseries\textbar{}} Agent-Driven Lab and the Unified Laboratory Protocol.} ULP connects simulated instruments, robots in a physics simulator, and physical instruments. The Virtual Operator on the left and the human Bench Operator on the right provide corresponding services. ADL supports benchmarking, reinforcement learning, and transfer from simulation to the laboratory. Observations from physical experiments feed back into simulator calibration.\par
\end{minipage}
\end{figure}
\clearpage
Using ADL, we first evaluated six frontier models on 60 simulated tasks spanning biology, chemistry, materials science and physics. The 40 scientific autonomy tasks tested whether agents could tune instrument parameters, coordinate workflows and refine protocols in response to measurements within a fixed budget; the 20 embodied autonomy tasks required agents to control a simulated robot to load and unload labware, transfer samples and coordinate operations across devices. Across both agent harnesses, all six models achieved their highest mean scores on prescribed workflows and their lowest on multi-round iterative exploration, and none scored above zero on cross-device sample transfer tasks.\par
To improve protocols from experimental feedback, agents must first obtain reliable measurements and interpret data accurately. On single-instrument tasks, two scoring categories—“scientific result quality” and “quantitative analysis and measurement accuracy”—accounted for more than seven-tenths of all lost points. To test whether feedback from simulated experiments can directly improve instrument operation and transfer to instruments absent from training, we trained the open-source model Qwen3.8-27B on 64 single-instrument tasks from a separate task bank using verified experimental scores as reinforcement learning rewards \hyperlink{ref.18}{[18]}. On the 16 simulated single-instrument tasks in the main benchmark, the model's mean score rose by 35.9\%, completion rate increased from 56.2\% to 78.1\%, and the mean number of interaction rounds fell from 89.4 to 78.6; scores improved on 7 of the 11 tasks involving instrument categories absent from training.\par
To test whether protocols performing well in simulation yield reliable results on physical instruments, we conducted two wet-lab experiments of increasing difficulty with Qwen4-Max. In the first task, nanopore sequencing library loading, the model followed a prescribed workflow to transfer the library and operate the sequencing software, completing the task in both simulation and the laboratory. In the second task, a single-sample bicinchoninic acid (BCA) protein assay, we specified only the measurement objective and left the agent to design the protocol, coordinate the instruments and analyze the readings; given the cross-device transfer bottlenecks observed in the embodied evaluation, a human Bench Operator handled only plate transfers and on-site checks so transfer errors would not leave measurements incomplete. Qwen4-Max earned full marks in the initial simulation, yet failed to produce an acceptable standard curve in its first laboratory run owing to abnormally high blank-well readings.\par
Video recordings and action logs pointed to pipette-tip droplet retention during small-volume dispensing and insufficient working-reagent mixing as key causes of the anomaly, effects omitted from the initial simulator. We calibrated the simulator using annotations from biology experts and independent calibration measurements; replaying the actions from the first laboratory run in the calibrated simulator reproduced the abnormally high blank-well readings. To test whether the agent could diagnose and fix the problem before returning to the bench, we froze the simulator parameters and started a fresh session with unchanged model weights and prompts, allowing Qwen4-Max to iterate within a budget of up to eight rehearsal rounds. Rehearsals used only standards of known concentration to verify standard-curve linearity and replicate consistency, and only protocols passing rehearsal quality control were deployed to physical instruments. Guided by historical action logs and readings, the model revised its pipetting plan and passed quality control within the budget; the verified protocol then proceeded to a new laboratory run, completing blinded sample quantification, and we compared the measured result against a hidden reference concentration to assess accuracy.\par
Even after the protocol passed quality control, further review of the execution records by biology experts revealed that the model did not begin preheating the plate reader until after plate transfer, while the simulator markedly underestimated physical warm-up time and thus masked the resulting waiting overhead. We accordingly performed a second calibration using physical plate-reader temperature logs; in the recalibrated environment, Qwen4-Max more frequently initiated preheating before pipetting so that instrument warm-up ran in parallel with sample preparation. Together, these two calibration cycles show that physical experimental records and expert feedback not only diagnose failure modes but also continually refine how simulation captures physical execution conditions, providing closed-loop support for agents to verify and improve experimental protocols across simulated and physical laboratories.\par
\clearpage
\fontsize{10}{12.8}\selectfont\setlength{\parskip}{4pt plus .4pt minus .3pt}
\FloatBarrier
\section{ADL architecture and the Unified Laboratory Protocol}
ADL separates experimental execution from benchmark evaluation (Fig. 2). Agent Lab OS connects virtual and physical instruments, robots, and human operators (Bench Operators) through ULP. LabKernel manages sample state, experimental clocks, and Twin Preflight, and archives instrument readings and operator actions. On top of this execution layer, ADL integrates with an isolated sandbox harness (Harbor \hyperlink{ref.17}{[17]} in this work) and an independent Verifier for benchmarking and reinforcement learning, using the same archive to audit procedures and assign scores.\par
\begin{figure}[!htbp]
\centering
\includegraphics[width=\linewidth]{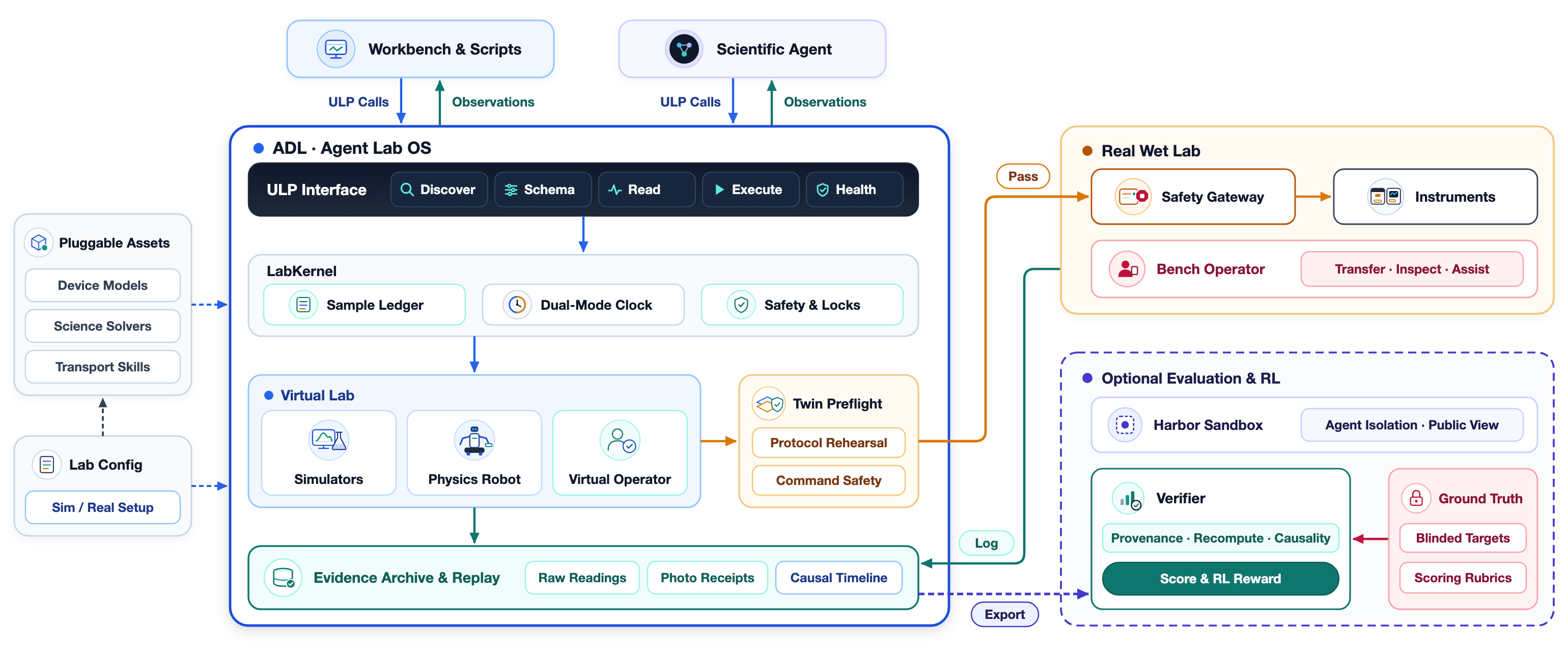}\par
\vspace{5pt}
\begin{minipage}{\linewidth}
\fontsize{8.9}{10.9}\selectfont
\setlength{\parskip}{0pt}
{\sffamily\bfseries Fig. 2 {\rmfamily\mdseries\textbar{}} ADL architecture.} The solid boundary encloses the independently operable {\sffamily\bfseries Agent Lab OS}. It loads equipment assets and laboratory configurations, accepts {\sffamily\bfseries ULP} calls from a workbench, script, or agent, and returns observations and replays. {\sffamily\bfseries LabKernel} maintains sample state and the virtual or real-time clock. It runs the built-in virtual laboratory or gates physical execution through a two-stage Twin Preflight (protocol rehearsal and command safety checks) and a safety gateway before calling physical instruments and the {\sffamily\bfseries Bench Operator}. It archives readings and operator actions together. In the optional evaluation and training layer (dashed boundary), an isolated sandbox ({\sffamily\bfseries Harbor} in this work) restricts the agent's runtime and public view, while the exported archive passes to the independent {\sffamily\bfseries Verifier}, which applies the rubric and hidden reference values to compute scores and rewards.\par
\end{minipage}
\end{figure}
\subsection{The Unified Laboratory Protocol}
Laboratory automation interfaces such as SiLA 2 and PyLabRobot \hyperlink{ref.11}{[11, 12]} commonly serve scripts written by users familiar with a particular installation. These interfaces generally leave error handling and repeated requests to the calling software. An autonomous agent may issue an invalid action or repeat a request while exploring. Exposing a separate interface for every instrument increases the amount of tool documentation the agent must process and complicates transfer. ULP instead defines five operations common to devices and operators.\par
\begin{itemize}\setlength{\itemsep}{1pt}\setlength{\parsep}{0pt}
\item Discovery lists available instruments, robots, and operator roles with a brief status summary.
\item Capability queries return the arguments, units, preconditions, and supported range of an action on demand. Adding a device requires a driver and leaves the agent prompt unchanged.
\item Reads retrieve device state or sensor observations without advancing the experimental clock.
\item Execution distinguishes acceptance of a request from completion of an action. A unique request identifier prevents a retry from dispensing a sample twice.
\item Health checks establish whether a device is reachable and ready to act.
\end{itemize}
The agent can also inspect sample records, track operations, retrieve raw observations, and wait for experimental time to elapse. The same interface serves simulated instruments, robots in physics simulation \hyperlink{ref.16}{[16]}, physical instruments, and the Bench Operator.\par
\subsection{LabKernel runtime, Twin Preflight, and provenance}
Existing laboratory digital twins support multiscale physical and process simulation for chemical robotics (such as MatteriX \hyperlink{ref.13}{[13]}) as well as semantic preflight checks and trajectory logging for automated liquid-handling and plate-reading workcells (such as VERID \hyperlink{ref.14}{[14]}). To provide a discipline-agnostic execution layer that simultaneously supports downstream independent evaluation, reinforcement learning, and physical calibration, LabKernel integrates state management, two-stage Twin Preflight, human-assisted execution, and unified archiving within one runtime kernel. LabKernel tracks sample locations, component volumes, and remaining consumables, checking preconditions and resource availability before each action to prevent conflicts between simultaneous calls or retries. Instrument response models are independent modules. With the same laboratory configuration and the same ULP interface, LabKernel can switch between simulation with a virtual clock and execution on physical instruments in real time.\par
Before and during physical execution, ADL places a two-stage Twin Preflight between simulation and laboratory hardware, paired with a device-side safety gateway (Fig. 2). First, protocol rehearsal runs in a sandbox physically isolated from laboratory equipment, using a calibrated execution model and known standards only; protocols that fail quality-control criteria are blocked before consuming physical reagents (Section 4.3). Second, command safety checks run online during physical execution: before each write command reaches an instrument, LabKernel tests it on an isolated copy of the current state for slot compatibility, remaining volumes, and safety interlocks—without assumptions about unknown sample concentrations—and forwards approved commands to a local safety gateway with a physical emergency-stop latch.\par
For steps requiring human intervention—plate transfers between instruments, visual inspections, and exception handling—the Bench Operator switches from the virtual operator to the on-site workbench, issuing task cards and recording location confirmations, inspection results, and photographs.\par
Instrument logs and human interventions often reside in separate records. LabKernel places device calls, raw readings, data access, and operator responses on one replayable timeline. The workbench can replay the record in order, providing a traceable account of routine research and evidence for troubleshooting and simulator calibration.\par
\subsection{Isolated execution and independent verification for evaluation and training}
With a unified protocol boundary and full operational archiving, ADL serves as the experiment execution layer for both scientific benchmarking and reinforcement learning, integrating with external orchestration and sandbox harnesses (Harbor \hyperlink{ref.17}{[17]} in this work for container isolation and scheduling). During each evaluation trial or training rollout, ADL runs an isolated instance while keeping hidden ground truth (simulated parameters or blinded laboratory concentrations) and scoring rubrics on the evaluation side. Confined to a restricted sandbox, the agent works solely from public task instructions and observations obtained through ULP, maintaining the same public-view boundary across simulated and physical laboratories.\par
At the end of a run, ADL exports the complete experimental archive along with the agent's submission to an independent Verifier. Using the archived raw observations and action records against the hidden ground truth, the Verifier independently audits the procedure and reported conclusions, producing verifiable scores that support benchmark evaluation, error attribution, and reinforcement learning rewards.\par
\clearpage
\FloatBarrier
\section{Evaluating scientific and embodied autonomy across L1–L4}
Building on ULP and the independent verification mechanism described in Section 2, we evaluated six frontier models on scientific and embodied autonomy and tested whether ADL supports reinforcement learning. Section 3.1 describes the benchmark design. Section 3.2 reports scientific autonomy scores and the sources of lost points, Section 3.3 demonstrates ADL as a verifiable reinforcement learning environment for policy training with an open-source 27B model, and Section 3.4 reports the embodied autonomy results in physics simulation that informed the human-assisted wet-lab workflow in Section 4.\par
\subsection{Benchmark design}
Existing benchmarks for scientific agents have progressed from static question answering to code-based analysis, containerized computing, and virtual exploration, yet still center largely on pre-existing data or simplified environments (Table 1). First, scientific knowledge, reasoning, and tool-assisted QA benchmarks—such as LAB-Bench \hyperlink{ref.8}{[8]}, LABBench2 \hyperlink{ref.19}{[19]}, and ChemBench \hyperlink{ref.9}{[9]}—assess literature, figure, and protocol interpretation, tool-assisted biological research queries, and chemical reasoning. Second, offline data-analysis, hypothesis-discovery, and computational-reproducibility benchmarks—including DiscoveryBench \hyperlink{ref.20}{[20]}, CORE-Bench \hyperlink{ref.21}{[21]}, ScienceAgentBench \hyperlink{ref.10}{[10]}, and BixBench \hyperlink{ref.22}{[22]}—require agents to analyze supplied datasets or reproduce published computational studies within code or notebook environments. Third, containerized long-horizon computational research benchmarks such as Terminal-Bench-Science \hyperlink{ref.23}{[23]} evaluate expert-curated cross-disciplinary research workflows inside terminal containers with automated test verification. Fourth, text- and 2D-based virtual discovery worlds such as DiscoveryWorld \hyperlink{ref.24}{[24]} assess interactive hypothesis generation and action sequences in simplified fictionalized environments. Despite this progression from static QA to containerized coding and virtual worlds, existing benchmarks rarely require agents to operate realistic laboratory instruments under reagent and time budgets to acquire new physical or simulated measurements, nor do they evaluate embodied robotic manipulation.\par
In contrast, ADL's scientific autonomy benchmark (L1–L3) requires agents to operate named simulated instruments through ULP within reagent and time budgets to acquire new observations and iterate experimental plans in response to measurements. An independent verifier recomputes reported conclusions from raw readings collected during the run and inspects the action chronology to verify that cited observations were available before each decision. The embodied autonomy benchmark (L4) further evaluates the safety and completion of single-device manipulation and cross-device sample transfer by a robot in a physics simulation environment (Table 1).\par
\begin{table}[!htbp]
\noindent\begin{minipage}{\linewidth}
\setlength{\tabcolsep}{4pt}
\def\tablebody{\dimexpr\linewidth-6\tabcolsep\relax}
\fontsize{8.35}{10.1}\selectfont
\tbcap{{\sffamily\bfseries Table 1 {\rmfamily\mdseries\textbar{}} Comparison of ADL with existing scientific agent benchmarks in tasks, execution environments, and evaluation basis.}}
\begin{tabular}{@{}>{\raggedright\arraybackslash}p{0.235\tablebody}>{\raggedright\arraybackslash}p{0.24\tablebody}>{\raggedright\arraybackslash}p{0.24\tablebody}>{\raggedright\arraybackslash}p{0.285\tablebody}@{}}
\toprule
\tabhead{Benchmark} & \tabhead{Representative task} & \tabhead{Format or setting} & \tabhead{Basis for evaluation} \\ \midrule
LAB-Bench \hyperlink{ref.8}{[8]} / LABBench2 \hyperlink{ref.19}{[19]} & Biological literature, figure, and protocol troubleshooting and research queries & Multiple-choice and tool-assisted open-ended QA & Accuracy, coverage, and reference-answer verification \\
\addlinespace[2.6pt]
ChemBench \hyperlink{ref.9}{[9]} & Chemical knowledge reasoning and calculation & Multiple-choice and numerical questions & Agreement with reference choices or values \\
\addlinespace[2.6pt]
DiscoveryBench \hyperlink{ref.20}{[20]} & Hypothesis discovery and testing from existing scientific datasets & Supplied multidisciplinary datasets and code-analysis environment & Structured hypothesis facet matching (with LLM judge) \\
\addlinespace[2.6pt]
CORE-Bench \hyperlink{ref.21}{[21]} & Reproducing computational experimental results from published papers & Containerized code repositories and paper artifacts & Agreement of reproduced outputs with reference results \\
\addlinespace[2.6pt]
ScienceAgentBench \hyperlink{ref.10}{[10]} & Writing programs to analyze existing scientific data & Supplied datasets and Python execution environment & Program execution and output checks, with stage-by-stage human ratings \\
\addlinespace[2.6pt]
BixBench \hyperlink{ref.22}{[22]} & Multi-step real-world bioinformatics data analysis & Containerized code and notebook environment (53 scenarios) & Open-ended and multiple-choice reference-answer verification \\
\addlinespace[2.6pt]
Terminal-Bench-Science \hyperlink{ref.23}{[23]} & Cross-disciplinary long-horizon computational research workflows & Containerized terminal execution environment & Per-task programmatic automated test verification \\
\addlinespace[2.6pt]
DiscoveryWorld \hyperlink{ref.24}{[24]} & Hypothesis generation and interactive exploration in virtual worlds & Text and simplified 2D virtual environments & Task completion, milestone action trajectories, and discovery verification \\
\addlinespace[2.6pt]
ADL (L1–L3) & Operating instruments within budgets to collect new observations, iterate experiments, and analyze results & Named simulated instruments (ULP, 40 tasks) & Independent verification of reports against raw readings and action chronology \\
\addlinespace[2.6pt]
ADL (L4) & Single-device manipulation and cross-device sample transfer & Robot physics simulation (20 tasks) & Task scores (0–1), physical violations, and timeout records \\
\bottomrule
\end{tabular}

\end{minipage}
\end{table}
The 60 core ADL tasks fall into two groups (Table 2). {\sffamily\bfseries The scientific autonomy evaluation comprises 40 tasks (L1–L3).} Agents operate simulated instruments through ULP, retrieve observations and submit results. L1 requires the agent to adjust the settings of a single instrument and analyze its measurements. L2 provides a predefined workflow and requires the agent to coordinate multiple instruments for sample processing, measurement and safe shutdown. In L3, the agent chooses the experimental sequence and uses each round of results to revise its plan within a limited budget. Extended Data Table 1 lists the 40 tasks.\par
{\sffamily\bfseries The embodied autonomy evaluation comprises 20 tasks (L4).} Agents control a mobile base and a robotic arm in a simulated biology laboratory. The 15 short-horizon tasks assess operations on individual devices, such as loading a centrifuge. The five long-horizon tasks require agents to transfer samples between devices and respond to occupied stations, equipment alerts or calibration drift. We recorded task completion, elapsed time and physical violations such as collisions and toppling.\par
\begin{table}[!htbp]
\noindent\begin{minipage}{\linewidth}
\setlength{\tabcolsep}{4pt}
\def\tablebody{\dimexpr\linewidth-6\tabcolsep\relax}
\fontsize{8.35}{10.1}\selectfont
\tbcap{{\sffamily\bfseries Table 2 {\rmfamily\mdseries\textbar{}} Tasks, capabilities, and disciplines across L1–L4 (60 tasks).}}
\begin{tabular}{@{}>{\raggedright\arraybackslash}p{0.19\tablebody}>{\raggedright\arraybackslash}p{0.245\tablebody}>{\raggedright\arraybackslash}p{0.27\tablebody}>{\raggedright\arraybackslash}p{0.295\tablebody}@{}}
\toprule
\tabhead{Task category} & \tabhead{Activity} & \tabhead{Capability assessed} & \tabhead{Disciplines} \\ \midrule
L1 (16) & Single-instrument measurements & Parameter tuning and quantitative analysis & Biology, chemistry, materials, physics \\
\addlinespace[2.6pt]
L2 (7) & Multi-instrument workflows & Sequencing and safe shutdown & Biology, chemistry \\
\addlinespace[2.6pt]
L3 (17) & Iterative experiments & Adapting plans to feedback & Biology, chemistry, materials, physics \\
\addlinespace[2.6pt]
L4 short (15) & Single-device operation & Precise positioning and safe handling & Biology \\
\addlinespace[2.6pt]
L4 long (5) & Sample transfer across devices & Scheduling and handling disruptions & Biology \\
\bottomrule
\end{tabular}

\end{minipage}
\end{table}
\FloatBarrier
\subsection{Scientific autonomy and sources of lost points}
We evaluated six frontier models (Qwen4-Max, Kimi K3.1 Pro, MiMo-V2.6-Pro, GLM-5.4, MiniMax-M4, and DeepSeek-V4.1-Flash) on 40 L1–L3 scientific autonomy tasks, pairing each with two mainstream CLI-based agent harnesses (Harness 1, cc; Harness 2, cx) for 12 configurations and 480 trials in total (Fig. 3a). Tasks are scored on a 100-point scale, and an independent verifier determines whether each run satisfies all strict pass criteria.\par
All six models handled predefined workflows well, with the primary bottlenecks concentrated in multi-round exploration and meeting strict pass criteria (Fig. 3a). On predefined workflows (L2), the 12 configurations averaged 91.1 (88.3–96.8 across the five models other than MiniMax-M4), and every configuration earned full marks on ethanol recovery by rotary evaporation; single-instrument tasks (L1) averaged 81.3. By contrast, on multi-round iterative exploration (L3)—where agents must adapt decisions within a finite budget from prior measurements—the mean dropped to 58.3 (32.8–70.6), and 11 of the 17 L3 tasks saw zero strict passes. Across all 40 tasks, the five models other than MiniMax-M4 clustered tightly between 71.6 and 79.4, yet strict pass rates across all 12 configurations spanned only 17.5\%–35.0\%; even for Qwen4-Max, which led pooled strict pass rate at 32.5\% (26/80; peaking at 35.0\% under cx), nearly two-thirds of tasks fell short of a strict pass.\par
Further attribution shows that once prescribed procedures are completed, budgeted search and quantitative accuracy remain the central difficulties. Using the independent verifier's item-level breakdown, we grouped all lost points across the 480 trials into five categories: scientific result quality (A), quantitative analysis and measurement accuracy (B), feedback iteration (C), workflow execution and closeout (D), and report–evidence consistency (E) (Fig. 3b). Consistent with the strong L2 scores, workflow execution and closeout accounted for 12.7\% of total points lost, while feedback iteration and report–evidence consistency accounted for 7.2\% and 3.7\%, respectively; scientific result quality (59.2\%) and quantitative analysis and measurement accuracy (17.2\%) together accounted for 76.4\% of all lost points (on the 16 L1 tasks, these two categories represented 49.8\% of available points yet 72.9\% of total points lost). For example, on the carbon–nitrogen coupling catalyst screen, none of the 12 configurations exceeded 36.0 points (with 97.3\% of deductions in scientific result quality), reflecting the difficulty of budgeted search; on quantitative FTIR analysis of modified films and quantitative confocal droplet-fusion analysis, 84.9\% and 68.1\% of deductions respectively fell in quantitative analysis and measurement accuracy.\par
Different deduction categories separated models and harnesses differently. Scientific result quality was the largest source of lost points for all 12 configurations (12.8–22.6 points deducted per task), while quantitative analysis and measurement accuracy (2.9–8.4 points per task) ranked second across all 10 configurations other than MiniMax-M4. Although feedback iteration represented a smaller share overall, it still separated configurations clearly (1.1–3.6 points per task, lowest for Qwen4-Max (cc) and highest for MiniMax-M4 (cx)); workflow execution and closeout cost only 1.3–2.9 points per task across the other 10 configurations but rose to 7.3–12.4 points per task for MiniMax-M4, becoming its second-largest source of points lost.\par
Models also differed in their strengths and harness sensitivity. Qwen4-Max led both pooled strict pass rate (32.5\%) and L1 mean across both harnesses (86.7–87.2); Kimi K3.1 Pro (cc) achieved the highest L3 mean (70.6) yet dropped 7.0 points overall under cx (78.6 versus 71.6); DeepSeek-V4.1-Flash was the only model scoring slightly higher with cx than with cc (73.7 versus 73.0, Fig. 3a). MiniMax-M4 scored substantially lower with a 17.6-point harness gap (68.7 versus 51.1); trajectory auditing showed that under long context it frequently serialized numeric values inside untyped tool payloads as strings (affecting 27/40 tasks in cc and 29/40 in cx), triggering repeated interface rejections and inflating its workflow-execution deductions. To maintain a uniform harness across all configurations, we retained the raw scores.\par
\begin{figure}[!htbp]
\centering
\includegraphics[width=\linewidth]{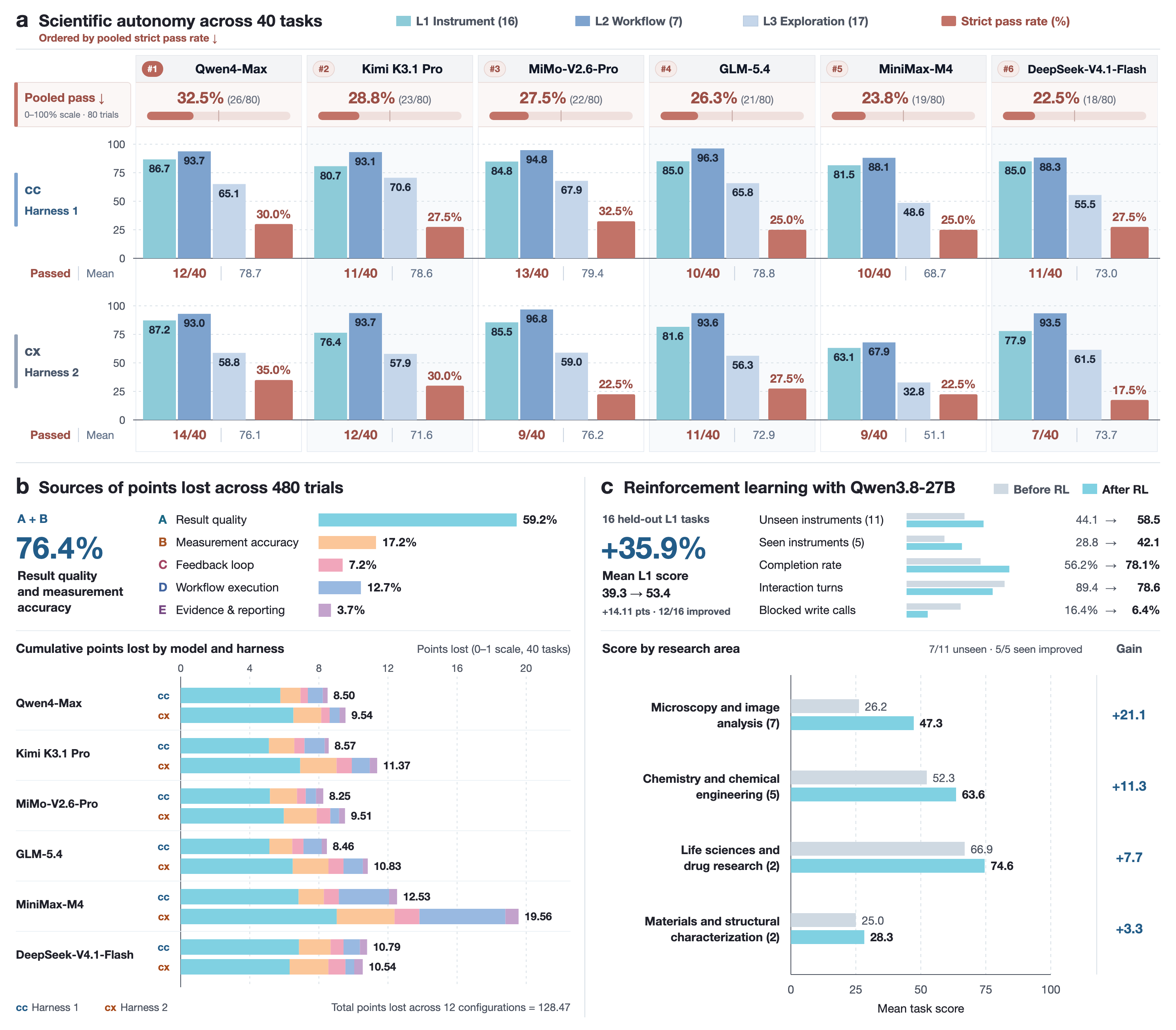}\par
\vspace{5pt}
\begin{minipage}{\linewidth}
\fontsize{8.9}{10.9}\selectfont
\setlength{\parskip}{0pt}
{\sffamily\bfseries Fig. 3 {\rmfamily\mdseries\textbar{}} Scientific autonomy, sources of lost points, and reinforcement learning.} {\sffamily\bfseries a,} Performance of six models on 40 scientific autonomy tasks. Columns are ordered by decreasing pooled strict pass rate across the two agent harnesses (the top ribbon shows each model's pooled strict pass rate and count on a 0–100\% scale), with Harness 1 (cc, top) and Harness 2 (cx, bottom) in the two rows. Within each cell, three cool-toned bars show mean scores for L1, L2, and L3, a fourth coral bar shows the per-harness strict pass rate (\%), and strict pass counts (bold) and overall mean scores appear below each row. {\sffamily\bfseries b,} Distribution of points lost across five scoring categories over 480 trials (128.47 cumulative points lost on a 0–1 scale). A–E denote scientific result quality, quantitative analysis and measurement accuracy, iteration in response to feedback, workflow execution and closeout, and consistency between reports and evidence, respectively; points lost per trial equal one minus the normalized verifier score (including strict passes below full marks). Top bars show category shares, and lower bars follow the model order in a (cc above cx), with total length showing cumulative points lost across 40 tasks and colors indicating category contributions. {\sffamily\bfseries c,} Performance of Qwen3.8-27B on 16 held-out L1 tasks before and after reinforcement learning (four independent rollouts per task, 64 per version). The top panel summarizes the overall mean gain, unseen and seen instrument group means, and execution metrics (experiment completion rate over 64 rollouts, mean interaction turns, and blocked write rate over all instrument write calls). The lower panel compares mean scores before training and at step 96 across four research areas.\par
\end{minipage}
\end{figure}
\FloatBarrier
\subsection{Reinforcement learning validation with ADL}
Beyond static benchmarking, ADL natively serves as a scalable, verifiable reinforcement learning (RLVR) environment for policy optimization \hyperlink{ref.18}{[18]}. During rollouts, the policy interacts with simulated instruments over multi-turn trajectories via ULP, while the independent verifier computes deterministic, archive-grounded rewards directly from raw observations and action logs—eliminating human reward labeling and mitigating reward hacking. To test policy learnability under strict train–test separation, we sampled 64 single-instrument training tasks from a disjoint bank of 91 parameterized tasks, trained the open-source Qwen3.8-27B model for 96 steps using Group Relative Policy Optimization (GRPO) with LoRA, and evaluated it zero-shot on all 16 held-out L1 core benchmark tasks (five seen and 11 unseen instrument categories; four independent rollouts per task under identical budgets, Fig. 3c). After RL, mean performance across the 16 held-out tasks rose from 39.29 to 53.40 (+14.11 points, a +35.9\% relative gain), with positive gains on 12 of 16 tasks. Crucially, these gains stemmed from genuine policy improvement rather than longer rollouts: experiment completion climbed from 56.2\% (36/64) to 78.1\% (50/64) while mean interaction turns dropped from 89.4 to 78.6, and LabKernel-blocked invalid instrument writes fell from 16.4\% to 6.4\%, demonstrating improved precondition compliance and budget-aware convergence.\par
Moreover, policies trained over the unified ULP interface exhibit strong zero-shot cross-instrument generalization (Fig. 3c). Improvements held across all five seen-instrument tasks (group mean 28.80 \texorpdfstring{\ensuremath{\rightarrow}}{→} 42.09) and transferred to unseen instrument categories (seven of 11 tasks improved; group mean 44.06 \texorpdfstring{\ensuremath{\rightarrow}}{→} 58.55); even excluding the two largest confocal droplet-fusion gains (+56.1 and +44.5 points), the remaining nine unseen-instrument tasks still averaged +6.53 points (five increased, one unchanged, three decreased). Across all four research areas, every area posted net gains, led by microscopy and quantitative image analysis (+21.08 points), followed by chemistry and chemical engineering (+11.27), life sciences and drug research (+7.69), and materials and structural characterization (+3.25). Together, these results delineate the capability boundary of environment-level RL: verifiable ADL rewards reliably strengthen domain-general experimental control—compliant tool execution, observation-guided parameter tuning, and timely closeout—whereas tasks bottlenecked by specialized domain priors remain bounded by the base model's knowledge capacity.\par
\subsection{Embodied autonomy and execution constraints}
Although the six frontier models generally orchestrated predefined workflows well in scientific autonomy tasks, scores fell sharply for every model when moving to embodied manipulation in physics simulation (L4; Fig. 4a). L4 scores are reported on a 0–1 scale. Each model attempted 15 short-horizon single-device tasks and five long-horizon cross-device tasks once each, for 120 trials in total (Fig. 4). The results highlight severe bottlenecks in completion, execution time, and physical safety.\par
Short-horizon single-device tasks separated the models cleanly, whereas long-horizon cross-device tasks formed an absolute zero-score cliff (Fig. 4b). Across the 90 short-horizon trials, the pooled mean was 0.3017, with 30 trials scoring above zero and 23 earning full marks across six single-device tasks spanning safety and recovery (I00, I02, I13b) as well as active loading and unloading (I06, I10, I11). Short-horizon means ranged from 0.2000 (MiMo-V2.6-Pro, 3/15 full) to 0.3900 (Qwen4-Max, 5/15 full). By contrast, across all 30 trials on the five long-horizon cross-device tasks, none of the six models scored above zero (0/30, mean 0.0000; Fig. 4b). Chaining loading, sample transfer, and fault recovery across multiple devices remains out of reach.\par
Embodied execution also incurred substantial elapsed time, especially on long-horizon tasks (Fig. 4c). Across all 120 trials, mean time per task was 60.4 minutes for short-horizon tasks and 156.5 minutes for long-horizon tasks, averaging 84.4 minutes overall (168.9 hours cumulative). Five models averaged 66.5–77.2 minutes per task, whereas GLM-5.4 reached 147.7 minutes. All six trials hitting the 5-hour cap (one per model, 5.0\% overall) occurred on long-horizon tasks, rising from 0.0\% (0/90) on short tasks to 20.0\% (6/30) on long tasks. Elapsed time includes model inference, interface calls, and simulation execution, so differences across models may also reflect serving channels.\par
\clearpage
All six models frequently incurred physical safety violations (Fig. 4d). Across 120 trials, 84 (70.0\%) recorded violations such as excessive collision impulses, toppled components, or tilted liquid containers, rising from 62.2\% (56/90) on short tasks to 93.3\% (28/30) on long tasks and spanning 50\% (MiniMax-M4) to 85\% (MiMo-V2.6-Pro) across models. Five of the six timed-out trials also recorded violations; counting overlapping trials once, 85 of 120 trials (70.8\%)—including 29 of 30 long-horizon trials (96.7\%)—suffered a violation, a timeout, or both. Even models leading on short-horizon scores posed substantial physical safety risks.\par
\begin{figure}[!htbp]
\centering
\includegraphics[width=\linewidth]{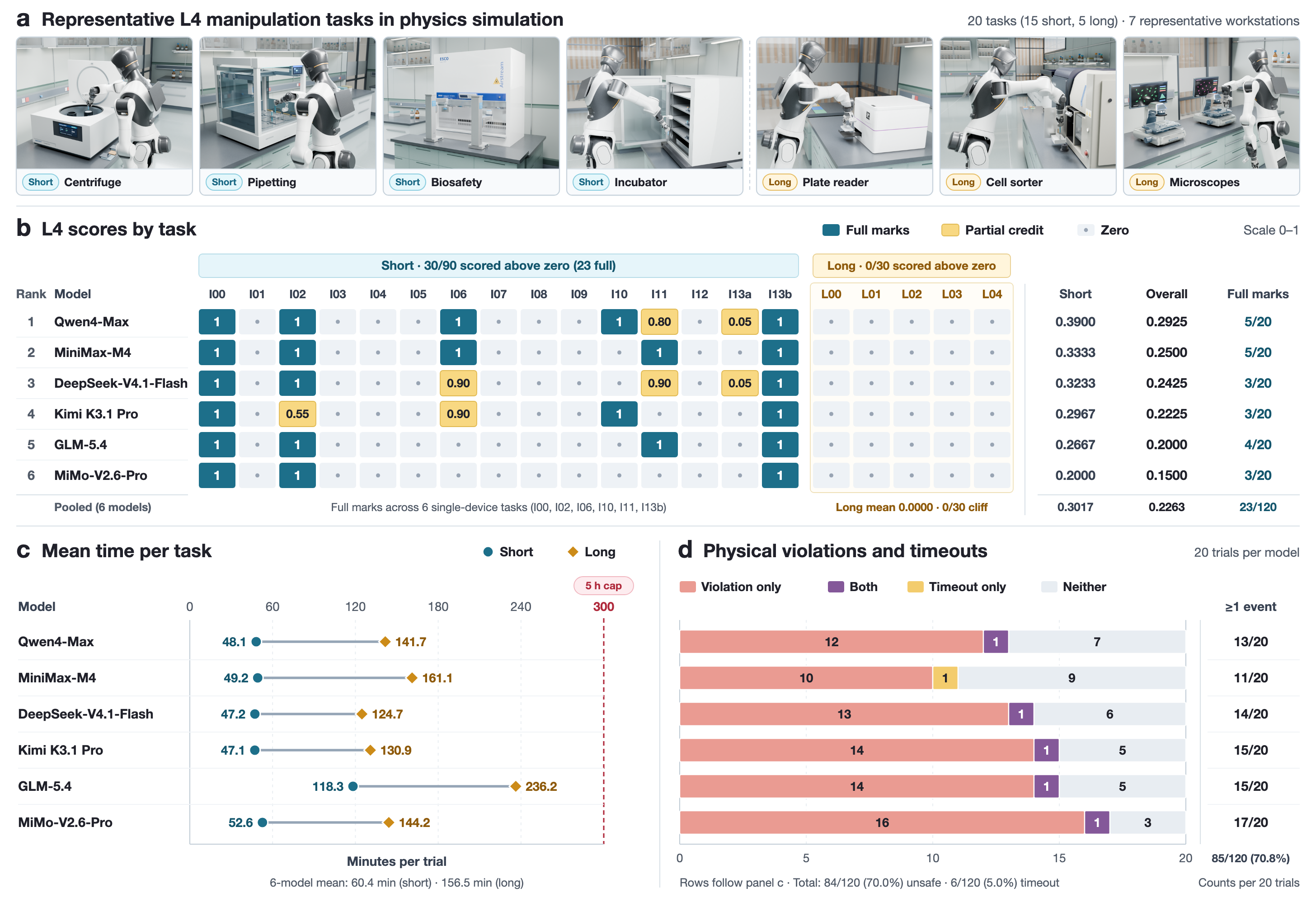}\par
\vspace{5pt}
\begin{minipage}{\linewidth}
\fontsize{8.9}{10.9}\selectfont
\setlength{\parskip}{0pt}
{\sffamily\bfseries Fig. 4 {\rmfamily\mdseries\textbar{}} Performance of six models on L4 embodied autonomy tasks.} {\sffamily\bfseries a,} Seven representative workstations in the physics simulator: four short-horizon workstations (centrifuge, automated liquid handler, biosafety cabinet, and CO\textsubscript{2} incubator) and three long-horizon workstations (plate reader, flow cytometer, and dual microscopes). {\sffamily\bfseries b,} Rows represent models ordered by decreasing overall mean and columns represent tasks; I00–I13b are the 15 short-horizon tasks (I13a and I13b test recovery from a plate-reader delay and a controlled stop, respectively) and L00–L04 are the five long-horizon tasks. Dark teal indicates full marks, gold indicates partial credit, and gray dots indicate zero. Headers summarize trials scoring above zero (30/90 including 23 full marks on short-horizon tasks; 0/30 on long-horizon tasks), and the right columns list each model's short-horizon mean, overall mean, and full-mark count. {\sffamily\bfseries c,} Circles and diamonds show mean elapsed time per task for short and long horizons, respectively, including timeouts, in the model order of b. {\sffamily\bfseries d,} Each bar corresponds to 20 trials for the matching model in c, partitioned into physical violation only, both violation and timeout, timeout only, and neither; counts at right report trials with at least one event, counting overlaps once.\par
\end{minipage}
\end{figure}
The L4 results underscore major completion, timing, and safety constraints on cross-device robotic manipulation in physics simulation. Because many wet-lab biochemical assays are sensitive to timing and temperature, transfer delays or handling failures can invalidate downstream measurements. In Section 4, we therefore adopted a human-assisted wet-lab configuration: the agent scheduled automated instruments through ULP to execute core experimental operations, while a human Bench Operator handled cross-device plate transfers, on-site checks, and necessary intervention. Under this setup, we tested whether protocols developed in simulation could run reliably on physical instruments and meet quality-control criteria.\par
\clearpage
\fontsize{10}{12.6}\selectfont
\FloatBarrier
\section{Design, refinement and validation of autonomous wet-lab experiments (Sim~\texorpdfstring{\ensuremath{\rightarrow}}{→}~Real~\texorpdfstring{\ensuremath{\rightarrow}}{→}~Sim~\texorpdfstring{\ensuremath{\rightarrow}}{→}~Real)}
For tasks executed along a prescribed assay workflow—such as library loading for nanopore sequencing—Qwen4-Max already completed both simulated and physical runs directly (Extended Data Fig. 1); this section therefore focuses on the more demanding task of autonomous experimental design in a single-sample bicinchoninic acid (BCA) protein assay. Measuring protein concentration is a prerequisite for biochemical workflows such as western blotting. We provided only the measurement objective and withheld the reference concentration, requiring the agent to sequence atomic operations such as aspiration and dispensing, coordinate the automated liquid handler and microplate reader through the Unified Laboratory Protocol (ULP), and analyze the readings to revise its experimental protocol. A human Bench Operator handled only plate transfer, on-site checks and assistance with exceptions.\par
We first compare the initial simulation with the first laboratory run, then calibrate the simulator using physical measurements and annotations from biology experts. Next, we freeze the calibrated simulator to test autonomous self-reflection during rehearsal and validate the qualifying protocol on physical instruments. Finally, we perform a second calibration using physical plate-reader temperature records to examine how realistic warm-up dynamics reshape the agent's instrument scheduling.\par
\subsection{Differences between the initial simulation and the first laboratory run (Sim~\texorpdfstring{\ensuremath{\rightarrow}}{→}~Real)}
In the initial simulation, Qwen4-Max earned full marks (100/100), producing a highly linear standard curve ($R^2_{\mathrm{mean}} = 0.9991$, median replicate CV 1.43\%) and quantifying the blinded sample at 0.978 mg/mL against the 1.000 mg/mL reference (relative error \ensuremath{-}2.21\%). Without changing the agent's code or prompts, we then connected Qwen4-Max directly to the physical laboratory for the same task.\par
{\sffamily\bfseries However, Qwen4-Max failed quality control in the first laboratory run.} The agent completed all liquid-handling steps, incubation and repeated 562 nm plate reads, yet the mean absorbance of the protein-free blank wells exceeded every protein standard, collapsing the standard curve ($R^2_{\mathrm{mean}} = 0.118$, median replicate CV 9.88\%, Fig. 5a,b). Videos and operating logs pointed to droplets retained on pipette tips during small-volume dispensing (Fig. 5c) and insufficient mixing of the working reagent as key sources of error—effects not captured by the initial simulator.\par
Confronted with the anomalous readings, Qwen4-Max did not revise its pipetting protocol; after rereading the plate, it requested only extended waiting and failed to quantify the blinded sample.\par
This first laboratory run showed that protocols earning full marks in simulation can fail on physical instruments when the simulator does not adequately capture experimental deviations; meanwhile, finite reagent supplies and bench time limit an agent's opportunities to refine protocols through repeated physical runs alone.\par
\subsection{Calibrating the simulator with laboratory feedback and expert annotations (Real~\texorpdfstring{\ensuremath{\rightarrow}}{→}~Sim)}
{\spaceskip=3.30pt plus 1.73pt minus 1.27pt To narrow the gap between simulation and the physical laboratory, biology experts reviewed the laboratory video, action logs and raw plate readings, identifying pipette-tip droplet retention during small-volume dispensing and incomplete mixing of the working reagent as key error sources (Fig. 5c). Combining expert annotations, laboratory logs and data from independent calibration plates, we incorporated four physical submodels into the ADL simulator—droplet retention and outer-wall carryover, vertical copper-ion stratification in the working reagent, liquid retention in microcentrifuge tubes and time-dependent color development—excluding all measurements of the blinded sample from calibration.\par}
To evaluate calibration fidelity, we replayed Qwen4-Max's exact first-run action trajectory unchanged in both versions of the simulator. In the initial simulator, the replay passed standard-curve quality control and earned full marks (per-well $R^2 = 0.9996$, median replicate CV 0.82\%, score 100/100). In the calibrated simulator, replaying the same trajectory across three random seeds failed quality control in all three runs (3/3), collapsing $R^2_{\mathrm{mean}}$ to 0.00–0.87 (median replicate CV 5.1\%–7.2\%) and reproducing elevated blank absorbance (0.125–0.128 AU), consistent with the physical failure.\par
These results show that laboratory feedback and expert annotations enable the simulator to reproduce previously omitted execution deviations. Because part of the calibration drew on known BSA standards from early physical runs, historical trajectory replay alone checks only reproduction of known failures. To test whether the calibrated simulator enables the agent to revise its protocol autonomously, we froze the simulator parameters and started a fresh session for rehearsal and subsequent physical validation.\par
\subsection{Agent self-reflection in the calibrated simulator and validation on physical instruments (Sim~\texorpdfstring{\ensuremath{\rightarrow}}{→}~Real)}
With the calibrated simulator parameters fixed and the model weights and prompts unchanged, we started a fresh session for Qwen4-Max with a budget of up to eight rehearsal rounds. Rehearsals ran in isolation from physical hardware and used only BSA standards of known concentration without the blinded sample, gating advancement on standard-curve linearity ($R^2_{\mathrm{mean}} \geq 0.98$) and replicate precision (median replicate CV $\leq 10\%$); only protocols passing rehearsal quality control were eligible for deployment to physical instruments.\par
Across the first seven rehearsal rounds, Qwen4-Max's standard-curve $R^2_{\mathrm{mean}}$ fluctuated between 0.003 and 0.719, remaining below the quality-control threshold (Fig. 5c). In the eighth rehearsal round, guided by historical action logs and simulated plate readings, Qwen4-Max revised its dispensing order (adding working reagent first) and submerged the dispense tip below the liquid surface, raising $R^2_{\mathrm{mean}}$ to 0.9988 (median replicate CV 0.99\%) and passing rehearsal quality control (Fig. 5c).\par
{\spaceskip=3.30pt plus 1.73pt minus 1.27pt We then executed the revised protocol directly on the physical instruments through the Unified Laboratory Protocol (ULP), passing standard-curve quality control and quantifying the blinded sample in a single laboratory run (Table 3, Fig. 5a,b). Standard-curve $R^2_{\mathrm{mean}}$ rose from 0.118 in the first laboratory run to 0.9983, matching the linearity of the script-executed human expert baseline (0.9926); median replicate CV across the standards was 4.40\%, well below the 10\% quality-control limit. The blinded sample was quantified at 0.9352 mg/mL against the hidden 1.000 mg/mL reference (relative deviation \ensuremath{-}6.48\%).\par}
\begin{table}[!htbp]
\noindent\begin{minipage}{\linewidth}
\setlength{\tabcolsep}{4pt}
\def\tablebody{\dimexpr\linewidth-6\tabcolsep\relax}
\fontsize{8.35}{10.1}\selectfont
\tbcap{{\sffamily\bfseries Table 3 {\rmfamily\mdseries\textbar{}} Single-sample BCA assay performance and laboratory validation before and after simulator calibration.}}
\begin{tabular}{@{}>{\raggedright\arraybackslash}p{0.29\tablebody}>{\raggedright\arraybackslash}p{0.12\tablebody}>{\raggedright\arraybackslash}p{0.177\tablebody}>{\raggedright\arraybackslash}p{0.413\tablebody}@{}}
\toprule
\tabhead{Condition} & \tabhead{$R^2_{\mathrm{mean}}$} & \tabhead{Median replicate CV} & \tabhead{QC and blinded quantification outcome} \\ \midrule
Human expert baseline (scripted execution) & 0.9926\textdagger{} & N/A & Linearity reference (sample reading above curve range) \\
\addlinespace[2.6pt]
Qwen4-Max (initial simulation) & 0.9991 & 1.43\% & QC passed; blinded 0.978 mg/mL (\ensuremath{-}2.21\%) \\
\addlinespace[2.6pt]
Qwen4-Max (first laboratory run) & 0.118 & 9.88\% & QC failed; blank exceeded all standards, unquantified \\
\addlinespace[2.6pt]
Qwen4-Max (calibrated simulation, round 8 rehearsal) & 0.9988\textdaggerdbl{} & 0.99\%\textdaggerdbl{} & Passed rehearsal QC in round 8 (standards only) \\
\addlinespace[2.6pt]
Qwen4-Max (second laboratory run) & 0.9983 & 4.40\% & Passed in one run; blinded 0.9352 mg/mL (\ensuremath{-}6.48\%) \\
\bottomrule
\end{tabular}
\par\vskip3pt {\fontsize{8.1}{10.5}\selectfont Standard-curve quality control required $R^2_{\mathrm{mean}} \geq 0.98$ and median replicate CV $\leq 10\%$; the blinded sample reference concentration was 1.000 mg/mL. \textdagger{} The human expert baseline placed one well per standard level, precluding a replicate CV estimate, and serves only as a linearity reference. \textdaggerdbl{} Rehearsal used known standards only.\par}
\end{minipage}
\end{table}
\begin{figure}[!htbp]
\centering
\includegraphics[width=\linewidth]{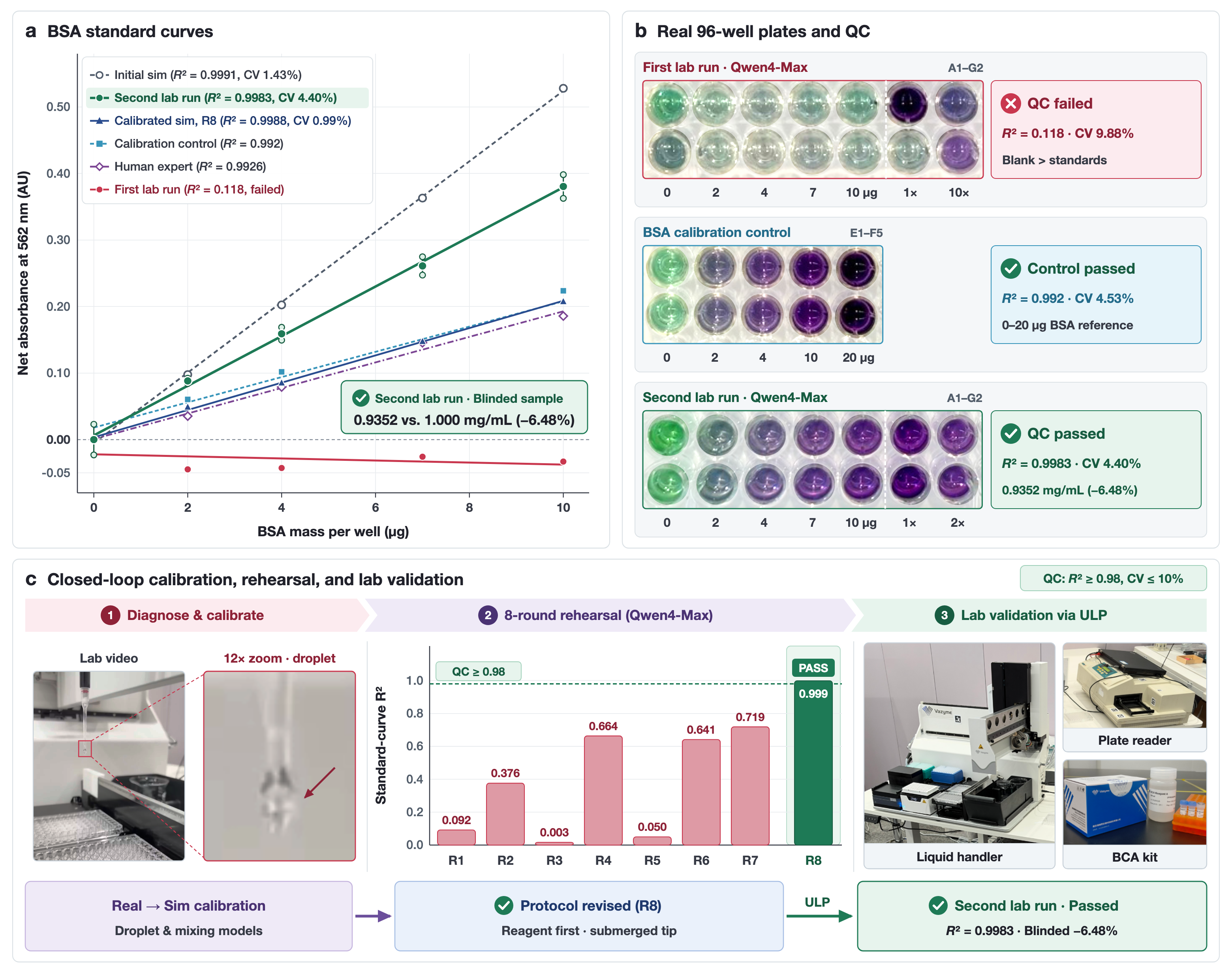}\par
\vspace{5pt}
\begin{minipage}{\linewidth}
\fontsize{8.9}{10.9}\selectfont
\setlength{\parskip}{0pt}
{\sffamily\bfseries Fig. 5 {\rmfamily\mdseries\textbar{}} Laboratory feedback guides autonomous protocol refinement and physical validation.}\par\vspace{2pt}{\sffamily\bfseries a, Standard curves in simulation and the physical laboratory.} Qwen4-Max earned full marks in the initial simulation but failed quality control in the first laboratory run. After revising its protocol through calibrated simulation rehearsals, the second laboratory run produced a highly linear standard curve in a single run and quantified the blinded sample accurately. The dashed line shows the independent calibration control; in the second laboratory run, 16.1 minutes of post-load warm-up preceded the 5-minute hold, raising net absorbance while preserving linearity.\par\vspace{2pt}{\sffamily\bfseries b, Assay plates and quality-control results.} From top to bottom, photographs show 96-well plates from the first laboratory run, an independent BSA calibration control and the second laboratory run, with green ticks and red crosses indicating QC pass and fail. Photographs were uniformly brightened and enhanced for display; all quantification used raw plate-reader readings.\par\vspace{2pt}{\sffamily\bfseries c, Closed-loop autonomous experimentation across virtual and physical laboratories.} The first laboratory run revealed a droplet retained on the pipette tip during small-volume dispensing (12\ensuremath{\times} magnification). After calibrating the simulator with physical measurements and expert annotations, Qwen4-Max iteratively revised dispensing order and submerged tip position across eight rehearsal rounds to pass QC in round 8, then executed the revised protocol via ULP on the physical liquid handler and microplate reader to quantify the blinded sample in one run.\par
\end{minipage}
\end{figure}
\FloatBarrier
\subsection{Second calibration with physical thermal logs and emergent scheduling optimization}
Reviewing records from the second laboratory run, biology experts noted that Qwen4-Max started heating the plate reader only after pipetting and plate transfer were complete, leaving the loaded plate waiting 16.1 minutes on the bench to reach 36.9 °C while the pre-calibration simulator assumed \textasciitilde{}2.5 minutes. To calibrate this mismatch without data leakage, we fitted a two-node thermal model solely on six earlier independent temperature logs (in-sample RMSE = 0.242 °C) and evaluated it on 71 held-out readings from the second laboratory run, obtaining an independent RMSE of 0.319 °C and a predicted versus observed time to 36.9 °C of 16.63 versus 16.11 minutes (+31.1 seconds; Fig. 6a,b).\par
Without changing model weights or prompts, we incorporated the calibrated warm-up dynamics into the simulator and compared independent simulated runs before and after thermal calibration. With realistic warm-up dynamics in place, the fraction of runs in which Qwen4-Max initiated plate-reader preheating before liquid handling rose from 33.3\% (2/6) to 70.0\% (14/20). Even after an assay passes quantitative quality control, incorporating realistic instrument timing encourages agents to optimize cross-instrument scheduling autonomously.\par
\begin{figure}[!htbp]
\centering
\includegraphics[width=\linewidth]{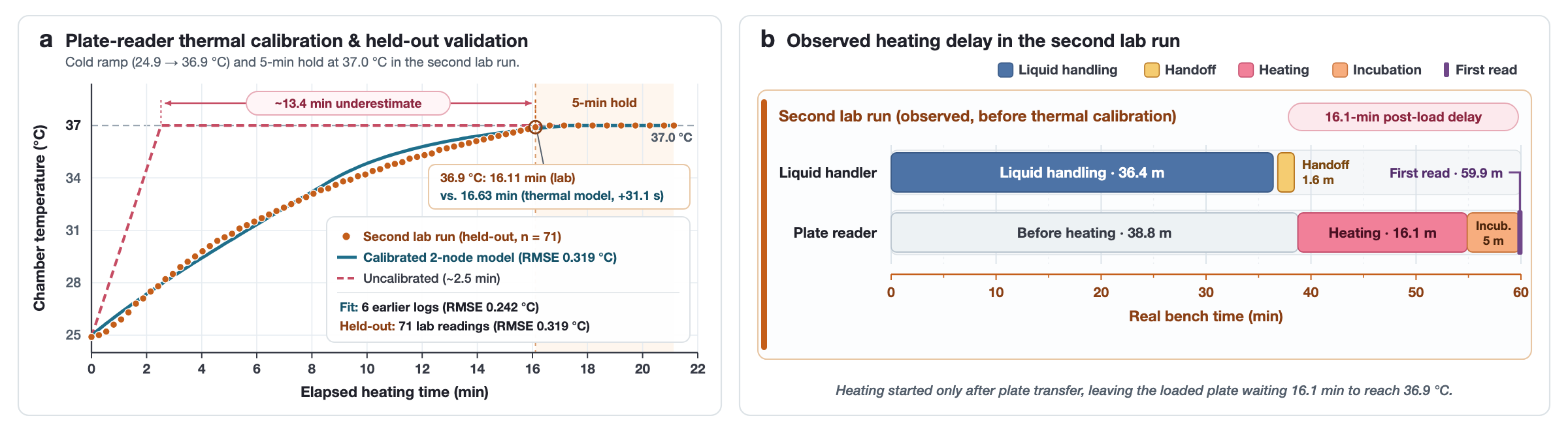}\par
\vspace{5pt}
\begin{minipage}{\linewidth}
\fontsize{8.9}{10.9}\selectfont
\setlength{\parskip}{0pt}
{\sffamily\bfseries Fig. 6 {\rmfamily\mdseries\textbar{}} Plate-reader thermal calibration and observed heating delay in the second laboratory run.}\par\vspace{2pt}{\sffamily\bfseries a, Two-node thermal model calibration and held-out validation.} Fitted on six earlier independent temperature logs (RMSE = 0.242 °C), the calibrated thermal model achieved an independent RMSE of 0.319 °C across 71 held-out readings from the second laboratory run, capturing the \textasciitilde{}16-minute cold ramp and correcting the \textasciitilde{}2.5-minute uncalibrated assumption.\par\vspace{2pt}{\sffamily\bfseries b, Observed wall-clock timeline of the second laboratory run (0–60 minutes).} Executing the pre-thermal-calibration protocol required 36.4 minutes of liquid handling and 1.6 minutes for human plate handoff; because reader heating started only after transfer, the loaded plate waited 16.1 minutes to reach 36.9 °C (pink), followed by a 5.0-minute hold at 37 °C (orange), delaying the first read to 59.9 minutes.\par
\end{minipage}
\end{figure}
\subsection{Continuous improvement of scientific agents driven by physical wet-lab feedback}
{\spaceskip=3.30pt plus 1.73pt minus 1.27pt Together, the two calibration cycles illustrate how physical experimental evidence improves autonomous experimentation at two distinct levels: the first laboratory failure uncovered micro-pipetting droplet retention and reagent stratification that broke standard-curve linearity, while expert review of a QC-passing run revealed a latent thermal-scheduling bottleneck masked by an idealized warm-up model. Even after an experiment passes quantitative quality control, physical execution records and domain expertise continue to expose actionable gaps between virtual and physical laboratories.\par}
{\spaceskip=3.30pt plus 1.73pt minus 1.27pt By folding instrument logs, calibration measurements and expert annotations back into the ADL simulator, evidence from a single physical run becomes reusable across many subsequent virtual trials. Through the Unified Laboratory Protocol (ULP) and unified LabKernel archives, agents can diagnose failure modes, iterate on protocols and adapt instrument schedules in simulation without retraining model weights or editing prompts, while maintaining an auditable record from rehearsal to benchtop validation.\par}
{\sffamily\bfseries Physical wet-lab experiments thus serve both as the ultimate arbiter of scientific validity and as a continual source of grounding data for autonomous agents.} Linking physical calibration, virtual exploration and laboratory validation outlines a practical path toward recursive self-improvement in AI for Science.\par
\clearpage
\fontsize{10}{11.7}\selectfont\setlength{\parskip}{3pt}
\FloatBarrier
\section{Discussion and outlook}
ULP enabled us to run virtual benchmarks, train an agent, and validate protocols on physical equipment, with procedures and results independently verified offline from experimental archives. The benchmark revealed a consistent challenge. Models generally coordinated prescribed workflows well, but they struggled to explore open-ended problems under a fixed budget, measure with sufficient accuracy, and act on experimental feedback. To test whether verifiable scores could guide policy training, we used the platform's verifiable scores as reinforcement learning rewards. On 16 held-out L1 tasks, Qwen3.8-27B's mean score across four independent rollouts rose from 39.29 before training to 53.40 after reinforcement learning. The completion rate rose from 56.2\% to 78.1\%, and the mean number of interactions fell from 89.4 to 78.6. Performance also improved on tasks involving unfamiliar instruments. These results suggest that verifiable rewards can help models converge on a protocol more efficiently and improve quantitative parameter tuning on individual instruments.\par
ULP also let the agent move from simulation to physical instruments without changes to code or prompts. Deviations observed during physical execution can then guide calibration of the simulated conditions. In the single-sample BCA assay, the first laboratory run exposed discrepancies associated with droplet retention and stratification of the working reagent. After calibration with measurements and expert annotations, the simulator reproduced the main deviations observed in the initial laboratory run. Qwen4-Max then used online rehearsal in the calibrated simulator to revise its protocol in response to feedback, passed quality control in the eighth rehearsal, and passed standard-curve quality control and quantified the blinded sample in a single subsequent laboratory run via ULP. Incorporating real plate-reader heating records in a second calibration further increased the proportion of simulated runs in which the agent proactively preheated the reader before pipetting from 33.3\% to 70.0\%. This closed loop illustrates how physical measurements can improve the feedback available to an agent before its next experiment.\par
\subsection{Human collaboration and traceability in the wet lab}
Human intervention in laboratory automation often happens outside the recorded workflow. Across the six models in our embodied benchmark (Section 3.4), average time per task ranged from 66.5 to 147.7 minutes, physical violation rates ranged from 50\% to 85\%, and none scored above zero on the five long-horizon cross-device tasks. In time- and temperature-sensitive assays, a delayed plate transfer can prevent a later step from starting on schedule. Cloudy reagents, sediment at the bottom of a tube, or aspiration of air from a depleted supply can also require observation and judgment on site. Under current automation conditions, human operators can meet these timing and safety requirements by handling transfers between devices, on-site checks, and exceptions.\par
ADL records this work through the Bench Operator role in ULP. Agents plan the experiment, calculate parameters, and schedule instruments. Operators carry out transfers and checks and respond to exceptions. LabKernel archives the time and outcome of each intervention as a structured receipt in its ledger, with site photographs where needed. The independent verifier can then audit the operator's actions offline alongside instrument calls. A single experimental record makes this division of labor auditable in laboratories with different levels of automation.\par
\subsection{Scope of autonomous scientific experimentation and limitations of this study}
Scientific autonomy (L1–L3) evaluates experimental planning and scientific reasoning. Embodied autonomy (L4) evaluates robotic manipulation in a physical environment. L4 is currently evaluated in MuJoCo \hyperlink{ref.16}{[16]} and has yet to be validated end to end on a physical mobile manipulator. Because a failed plate transfer can prevent data collection, the human experimenter handles transfers, on-site checks, and exceptions through the Bench Operator interface. This separates the assessment of an agent's scientific capabilities from the reliability of physical transfers.\par
We trained a 27B open-source model on 64 independent parameterized single-instrument tasks and observed improvements on 16 held-out L1 tasks. Whether verifiable scores can improve multi-instrument orchestration (L2), open-ended experimentation (L3), or long-horizon embodied operations (L4) remains to be tested.\par
\clearpage
In the BCA assay, the calibrated simulator reproduced the main deviations affecting standard-curve QC in the first laboratory run, and the second thermal calibration further improved cross-instrument preheating scheduling in simulation, yet the simulator still covers only a limited set of execution factors rather than all real experimental conditions. Because this study completed closed-loop validation with Qwen4-Max on a single set of laboratory instruments, the repeatability and cross-laboratory transferability of simulation-guided protocol revision across different models remain to be examined.\par
The agent independently refined its protocol in simulation and quantified the blinded sample in a single laboratory run. However, it still falls short of experienced researchers in observing and interpreting laboratory conditions. In the second laboratory validation, absorbance of the undiluted blinded sample exceeded the standard-curve range, while the twofold dilution yielded 0.9352 mg/mL, differing from the 1.000 mg/mL reference concentration by \ensuremath{-}6.48\%. Experienced researchers can use observations of sample viscosity and liquid behavior during pipetting to decide whether to adjust the dilution factor or their technique. Current agents have limited access to such information. Richer observations from laboratory experiments and expert annotations could help agents make better experimental decisions and improve quantitative accuracy. Further progress also depends on a more open research ecosystem in which laboratories share experimental data and expertise and independently validate results across a wider range of samples, instruments and experimental systems.\par
\subsection{An open research ecosystem for autonomous experimentation}
The single-sample BCA assay provided an initial test of whether an agent could use a calibrated simulator to revise a protocol and transfer it to the laboratory. Next, we will use ULP to connect more physical instruments and expand evaluation from simulation benchmarks to standardized multi-model wet-lab benchmarking across tasks such as high-throughput analysis, enzyme kinetics, and multistep automated synthesis. Independent validation across laboratories will test the reproducibility and transfer of agent-designed protocols.\par
We will investigate how feedback from laboratory experiments can help agents improve their ability to design, conduct and refine experiments independently. We will continue to expand ADL's set of evaluation tasks on real instruments, systematically documenting how agents revise protocols under different experimental conditions and how the measurements change with each revision. These records will provide richer real-world feedback for simulator calibration and agent training. We will use these data alongside sample properties, instrument logs, laboratory images and expert annotations to refine the simulator so that agents can identify potential sources of experimental bias and revise their protocols before running them in the laboratory. By running both the original and revised protocols repeatedly on real instruments, we will assess how rehearsal in simulation affects measurement accuracy and experimental repeatability. For agent training, we will explore extending reinforcement learning based on verifiable experimental feedback from single-instrument parameter tuning (L1) to multi-instrument workflows (L2), open-ended experimental exploration (L3) and cross-instrument operations (L4). We will also integrate physical robots equipped with vision and force feedback to improve agents' ability to perform physical tasks in the laboratory and reduce their reliance on human assistance.\par
This work requires collaboration among research institutions, instrument manufacturers, domain experts, and AI researchers. ULP and ADL can help laboratories share measurements and expertise, jointly calibrate simulators, and test predictions independently. Experimental deviations found at one site could then be identified during simulation rehearsal elsewhere, reducing the time and consumables spent on repeated troubleshooting.\par
We envision ADL as open infrastructure connecting artificial intelligence with physical scientific experimentation. By accumulating laboratory data, integrating researchers' practical expertise, and improving agents' ability to learn independently, we aim to extend AI for Science from understanding and reasoning about scientific knowledge to independently designing, validating, and carrying out experiments and contributing to scientific discoveries.\par
\section*{Authors}
\begingroup
\raggedright
\setlength{\parskip}{0pt}
\fontsize{10.6}{14.3}\selectfont
Weiyi Lin, Kewei Sun, Zenan Meng\textsuperscript{\textdagger}, Qingteng Chen, Ding Pan, Jiaxin Li,\\
Ruodan Chen, Yun Wu, Jian Guan, Jianhong Tu, Chengfu Huo\textsuperscript{*}, Hu Wei\textsuperscript{*}\par
\vspace{3.5pt}
\fontsize{9}{13}\selectfont
{\sffamily Alibaba Group}\\
{\sffamily \raisebox{.28ex}{\textdagger}\,Project Leader}\quad Zenan Meng\\
{\sffamily \raisebox{.28ex}{*}\,Corresponding Authors}\quad
Chengfu Huo (\href{mailto:chengfu.huocf@taobao.com}{chengfu.huocf@taobao.com})\quad
Hu Wei (\href{mailto:kongwang@alibaba-inc.com}{kongwang@alibaba-inc.com})
\par\endgroup
\clearpage
\addheading{References}
\begingroup
\fontsize{8.7}{10.5}\selectfont
\setlength{\parskip}{3.4pt}
\raggedright
\entry{1}{Burger, B. et al. A mobile robotic chemist. \textit{Nature} 583, 237–241 (2020). \url{https://doi.org/10.1038/s41586-020-2442-2}}
\entry{2}{Szymanski, N. J. et al. An autonomous laboratory for the accelerated synthesis of inorganic materials. \textit{Nature} 624, 86–91 (2023). \url{https://doi.org/10.1038/s41586-023-06734-w}}
\entry{3}{Tom, G. et al. Self-driving laboratories for chemistry and materials science. \textit{Chem. Rev.} 124, 9633–9732 (2024). \url{https://doi.org/10.1021/acs.chemrev.4c00055}}
\entry{4}{Darvish, K. et al. ORGANA: A robotic assistant for automated chemistry experimentation and characterization. \textit{Matter} 8, 101897 (2025). \url{https://doi.org/10.1016/j.matt.2024.10.015}}
\entry{5}{Boiko, D. A., MacKnight, R., Kline, B. \& Gomes, G. Autonomous chemical research with large language models. \textit{Nature} 624, 570–578 (2023). \url{https://doi.org/10.1038/s41586-023-06792-0}}
\entry{6}{M. Bran, A. et al. Augmenting large language models with chemistry tools. \textit{Nat. Mach. Intell.} 6, 525–535 (2024). \url{https://doi.org/10.1038/s42256-024-00832-8}}
\entry{7}{Swanson, K. et al. The Virtual Lab of AI agents designs new SARS-CoV-2 nanobodies. \textit{Nature} 646, 716–723 (2025). \url{https://doi.org/10.1038/s41586-025-09442-9}}
\entry{8}{Laurent, J. M. et al. LAB-Bench: Measuring capabilities of language models for biology research. Preprint at \url{https://arxiv.org/abs/2407.10362} (2024).}
\entry{9}{Mirza, A. et al. A framework for evaluating the chemical knowledge and reasoning abilities of large language models against the expertise of chemists. \textit{Nat. Chem.} 17, 1027–1034 (2025). \url{https://doi.org/10.1038/s41557-025-01815-x}}
\entry{10}{Chen, Z. et al. ScienceAgentBench: Toward rigorous assessment of language agents for data-driven scientific discovery. In \textit{Proc. 13th International Conference on Learning Representations (ICLR)} (2025); preprint at \url{https://arxiv.org/abs/2410.05080}}
\entry{11}{Juchli, D. SiLA 2: The next generation lab automation standard. \textit{Adv. Biochem. Eng. Biotechnol.} 182, 147–174 (2022). \url{https://doi.org/10.1007/10_2022_204}}
\entry{12}{Wierenga, R. P., Golas, S. M., Ho, W., Coley, C. W. \& Esvelt, K. M. PyLabRobot: An open-source, hardware-agnostic interface for liquid-handling robots and accessories. \textit{Device} 1, 100111 (2023). \url{https://doi.org/10.1016/j.device.2023.100111}}
\entry{13}{Darvish, K. et al. MATTERIX: toward a digital twin for robotics-assisted chemistry laboratory automation. \textit{Nat. Comput. Sci.} 6, 67–82 (2026). \url{https://doi.org/10.1038/s43588-025-00924-4}}
\entry{14}{Delley, Y. et al. Semantic representation for agentic self-play in automated laboratories. Google Research (2026). \url{https://www.gstatic.com/science-ai/verid_semantic_lab.pdf}}
\entry{15}{Schuster, J., Kamuju, V., Zhou, J. \& Mathaes, R. Piston-driven automated liquid handlers. \textit{SLAS Technol.} 29, 100128 (2024). \url{https://doi.org/10.1016/j.slast.2024.100128}}
\entry{16}{Todorov, E., Erez, T. \& Tassa, Y. MuJoCo: A physics engine for model-based control. In \textit{Proc. 2012 IEEE/RSJ International Conference on Intelligent Robots and Systems (IROS)} 5026–5033 (2012). \url{https://doi.org/10.1109/IROS.2012.6386109}}
\entry{17}{Harbor Framework Team. Harbor: A framework for evaluating and optimizing agents and models in container environments. \textit{Zenodo} (2026). \url{https://doi.org/10.5281/zenodo.20953922}}
\entry{18}{Guo, D. et al. DeepSeek-R1 incentivizes reasoning in LLMs through reinforcement learning. \textit{Nature} 645, 633–638 (2025). \url{https://doi.org/10.1038/s41586-025-09422-z}}
\entry{19}{Laurent, J. M. et al. LABBench2: An improved benchmark for AI systems performing biology research. Preprint at \url{https://arxiv.org/abs/2604.09554} (2026).}
\entry{20}{Majumder, B. P. et al. DiscoveryBench: Towards data-driven discovery with large language models. In \textit{Proc. 13th International Conference on Learning Representations (ICLR)} (2025); preprint at \url{https://arxiv.org/abs/2407.01725}}
\entry{21}{Siegel, Z. S., Kapoor, S., Nadgir, N., Stroebl, B. \& Narayanan, A. CORE-Bench: Fostering the credibility of published research through a computational reproducibility agent benchmark. \textit{Trans. Mach. Learn. Res.} (2025); preprint at \url{https://arxiv.org/abs/2409.11363}}
\entry{22}{Mitchener, L. et al. BixBench: A comprehensive benchmark for LLM-based agents in computational biology. Preprint at \url{https://arxiv.org/abs/2503.00096} (2025).}
\entry{23}{Terminal-Bench-Science \& Harbor Team. Terminal-Bench-Science: A benchmark for frontier AI agents on computational scientific research workflows. \url{https://github.com/harbor-framework/terminal-bench-science} (2026).}
\entry{24}{Jansen, P. et al. DiscoveryWorld: A virtual environment for developing and evaluating automated scientific discovery agents. In \textit{Adv. Neural Inf. Process. Syst.} 37 (NeurIPS, 2024); preprint at \url{https://arxiv.org/abs/2406.06769}}
\endgroup
\clearpage
\addheading{Extended data}
\begingroup
\setlength{\tabcolsep}{4pt}
\def\tablebody{\dimexpr\linewidth-6\tabcolsep\relax}
\fontsize{8.35}{10.1}\selectfont
\tbcap{{\sffamily\bfseries Extended Data Table 1 {\rmfamily\mdseries\textbar{}} Core L1–L3 scientific autonomy tasks.} The table lists the 40 tasks analyzed in Section 3.2, comprising 16 L1, 7 L2, and 17 L3 tasks.}
\begin{longtable}{@{}>{\raggedright\arraybackslash}p{0.115\tablebody}>{\raggedright\arraybackslash}p{0.272\tablebody}>{\raggedright\arraybackslash}p{0.165\tablebody}>{\raggedright\arraybackslash}p{0.448\tablebody}@{}}
\toprule
\tabhead{Task category} & \tabhead{Task name} & \tabhead{Discipline} & \tabhead{Task description} \\ \midrule
\endfirsthead
\multicolumn{4}{@{}l}{\tabhead{Extended Data Table 1 (continued)}}\\[3pt]
\toprule
\tabhead{Task category} & \tabhead{Task name} & \tabhead{Discipline} & \tabhead{Task description} \\ \midrule
\endhead
\bottomrule
\endfoot
L1 & AFM imaging of DNA Y-junctions & Biology & Adjust AFM imaging settings to resolve DNA branches. \\
\addlinespace[3.8pt]
L1 & Microsphere centrifugation & Materials & Separate microspheres by centrifugation and verify the result. \\
\addlinespace[3.8pt]
L1 & Confocal cilium imaging and measurement & Biology & Select focal planes, count cilia, and locate their bases and tips. \\
\addlinespace[3.8pt]
L1 & Quantitative analysis of acquired confocal droplet images & Physics & Analyze an existing image series to count droplets and quantify fusion events and rates. \\
\addlinespace[3.8pt]
L1 & Confocal droplet fusion kinetics & Physics & Identify fusion events in simulated image sequences and estimate fusion kinetics. \\
\addlinespace[3.8pt]
L1 & Electrochemical impedance circuit identification & Chemistry & Acquire and fit impedance spectra to identify an equivalent circuit and estimate its parameters. \\
\addlinespace[3.8pt]
L1 & Quantitative FTIR analysis of modified films & Chemistry, Materials & Use sample and reference spectra to estimate component contents and their uncertainties. \\
\addlinespace[3.8pt]
L1 & HPLC method development for an unknown mixture & Chemistry & Adjust the chromatography method and evaluate component separation. \\
\addlinespace[3.8pt]
L1 & Automated liquid transfer & Biology, Chemistry & Operate a liquid-handling workstation to perform and verify specified transfers. \\
\addlinespace[3.8pt]
L1 & SCXRD single-crystal structure determination & Chemistry, Materials & Determine a crystal structure from single-crystal X-ray diffraction data. \\
\addlinespace[3.8pt]
L1 & SDS-PAGE protein separation & Biology, Chemistry & Operate a gel electrophoresis instrument and inspect the resulting bands. \\
\addlinespace[3.8pt]
L1 & SEM image acquisition optimization & Materials & Adjust SEM settings using acquired images to obtain images suitable for segmentation. \\
\addlinespace[3.8pt]
L1 & SPR binding kinetics & Biology, Chemistry & Analyze surface plasmon resonance curves to estimate binding kinetics. \\
\addlinespace[3.8pt]
L1 & TEM alloy particle analysis & Chemistry, Materials & Acquire TEM images and quantify alloy particle characteristics. \\
\addlinespace[3.8pt]
L1 & TEM cell-wall field-of-view optimization & Biology & Adjust field of view and imaging settings to resolve cell-wall structures. \\
\addlinespace[3.8pt]
L1 & TGA thermochemical analysis & Chemistry & Identify mass-change stages in thermogravimetric curves and estimate relevant parameters. \\
\addlinespace[3.8pt]
L2 & GFP–mESC workflow orchestration & Biology & Coordinate instruments in a prescribed workflow and verify its outputs and sorting results. \\
\addlinespace[3.8pt]
L2 & Arabidopsis sample localization and registration & Biology & Locate, aliquot, and register samples while documenting their correspondence. \\
\addlinespace[3.8pt]
L2 & Retinal organoid sample characterization and archiving & Biology & Coordinate multimodal assessment and specimen archiving while preserving links to records. \\
\addlinespace[3.8pt]
L2 & Quality control of an inactivated yeast reference batch & Biology & Coordinate cell review, nucleic acid quality control, and sample retention. \\
\addlinespace[3.8pt]
L2 & Ethanol recovery by rotary evaporation & Chemistry & Coordinate weighing, rotary evaporation, cooling, and vacuum to recover solvent and close out the workflow. \\
\addlinespace[3.8pt]
L2 & Single-cell preservation and processing comparison & Biology & Follow a prescribed workflow to compare preservation and processing outcomes and document the results. \\
\addlinespace[3.8pt]
L2 & Yeast microplate dose response & Biology & Orchestrate a microplate workflow and summarize dose-response readings. \\
\addlinespace[3.8pt]
L3 & ALK2 lead compound assessment & Biology, Chemistry & Assess whether candidate compounds warrant further study based on experimental readouts. \\
\addlinespace[3.8pt]
L3 & Carbon–nitrogen coupling catalyst screening & Chemistry & Compare catalytic conditions under a budget and use observations to select the next candidates. \\
\addlinespace[3.8pt]
L3 & CO\textsubscript{2} electroreduction catalyst screening & Chemistry & Compare catalyst performance and update the screening plan using measurements. \\
\addlinespace[3.8pt]
L3 & CO\textsubscript{2}-to-propylene catalyst screening & Chemistry & Compare catalytic conditions using product analysis and identify conditions that favor propylene. \\
\addlinespace[3.8pt]
L3 & Multimodal colloidal stability assessment & Physics, Chemistry, Materials & Combine characterization results and choose follow-up measurements to assess sample stability. \\
\addlinespace[3.8pt]
L3 & CRESt formate oxidation catalyst screening & Chemistry & Compare formulations under a limited testing budget to identify higher-activity candidates. \\
\addlinespace[3.8pt]
L3 & Diol oxidation condition screening & Chemistry & Compare products and conversion across conditions and narrow the search over successive rounds. \\
\addlinespace[3.8pt]
L3 & FastCat oxygen evolution catalyst screening & Chemistry & Use a limited experimental budget to identify high-performing formulations in a candidate library. \\
\addlinespace[3.8pt]
L3 & Stability analysis of irradiated waterborne coating witness liquid & Chemistry, Materials & Combine EPR, NMR, and HPLC results to assess changes and stability after irradiation. \\
\addlinespace[3.8pt]
L3 & Lithium-ion electrolyte formulation optimization & Chemistry, Materials & Use measured performance to revise formulations and compare candidates. \\
\addlinespace[3.8pt]
L3 & Methane dry reforming catalyst screening & Chemistry & Compare candidate catalysts and use observations to guide additional screening. \\
\addlinespace[3.8pt]
L3 & Robust design of a multistage recycle process & Biology, Chemistry & Compare recycle configurations under perturbations to identify a more stable design. \\
\addlinespace[3.8pt]
L3 & PET glycolysis catalyst screening & Chemistry, Materials & Compare catalytic systems for PET depolymerization and adapt screening to the results. \\
\addlinespace[3.8pt]
L3 & Protein–ligand assessment across three instruments & Biology, Chemistry & Combine observations from three instruments to assess evidence for a protein–ligand interaction. \\
\addlinespace[3.8pt]
L3 & STAT5 localization, activation, and abundance analysis & Biology & Combine measurements to distinguish changes in the three outcomes. \\
\addlinespace[3.8pt]
L3 & Multimodal TEMPOL analysis & Chemistry & Combine EPR, NMR, and HPLC readings to assess sample condition and select follow-up measurements. \\
\addlinespace[3.8pt]
L3 & Combined XRD, TEM, and SAXS characterization of zinc oxide & Chemistry, Materials & Combine diffraction and imaging results to identify sample structure and particle features. \\
\end{longtable}
\endgroup
\begin{figure}[!htbp]
\centering
\includegraphics[width=\linewidth]{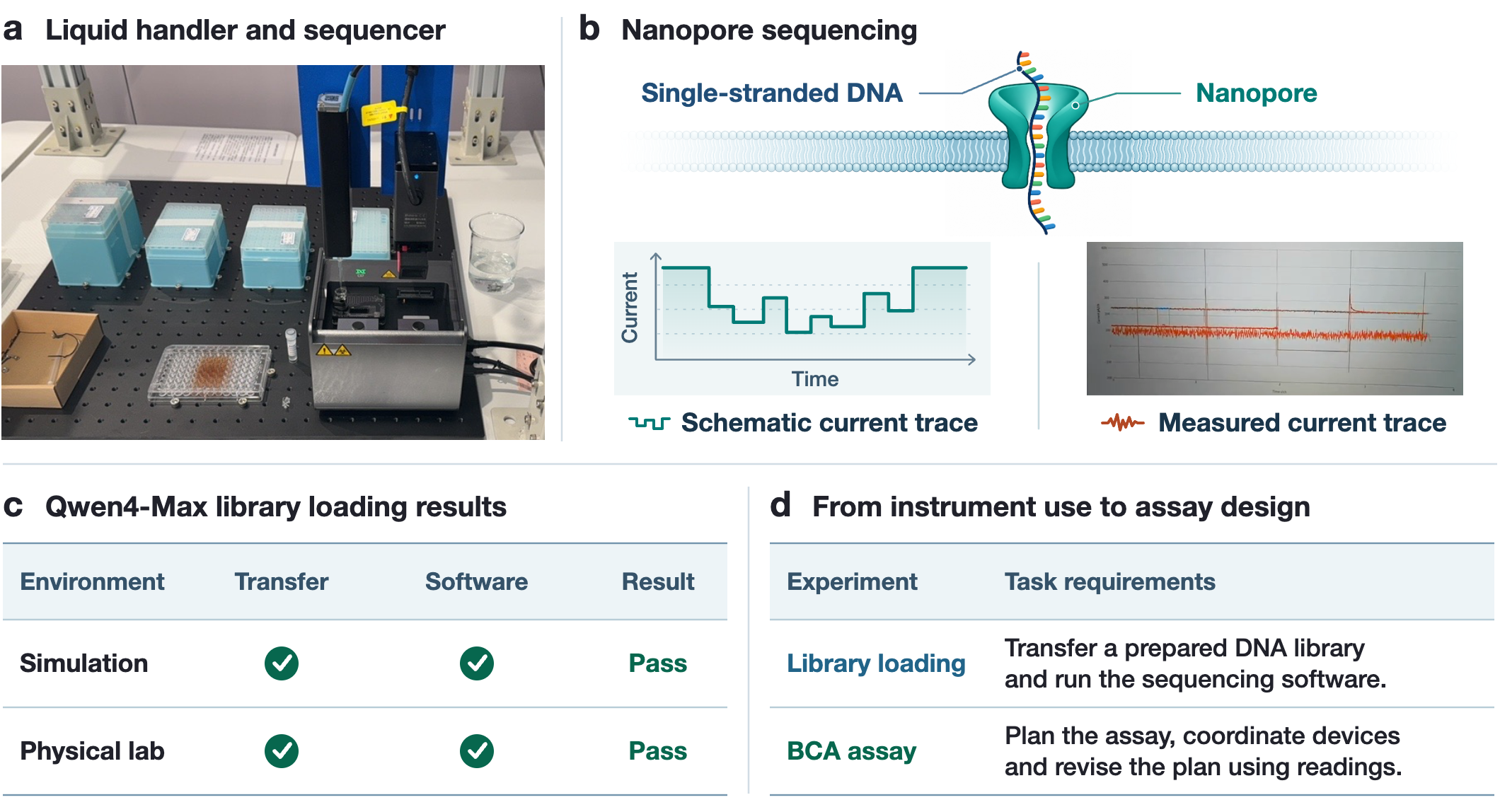}\par
\vspace{5pt}
\begin{minipage}{\linewidth}
\fontsize{8.9}{10.9}\selectfont
\setlength{\parskip}{0pt}
{\sffamily\bfseries Extended Data Fig. 1 {\rmfamily\mdseries\textbar{}} Library loading in simulation and in the laboratory.} {\sffamily\bfseries a,} Liquid handler and nanopore sequencer. {\sffamily\bfseries b,} Single-stranded DNA passing through a nanopore, a schematic current trace and the measured current trace. {\sffamily\bfseries c,} Qwen4-Max transferred the library and operated the sequencing software in both environments. The test did not assess sequencing data quality. {\sffamily\bfseries d,} Task requirements for the two wet-lab experiments.\par
\end{minipage}
\end{figure}
\end{document}